\documentclass[runningheads]{llncs}

\usepackage{newtxtext}       %
\usepackage[varvw]{newtxmath}       

\usepackage{graphicx}

\usepackage{xcolor}

\usepackage{array}    
\usepackage{tabularx} 
\usepackage{booktabs} 

\usepackage[margin=1in]{geometry}

\usepackage{float}

\usepackage{placeins}

\usepackage{capt-of}

\usepackage{fancyhdr}

\usepackage{enumitem}
\setlist{nosep,leftmargin=*}
    

\begin{document}
\title{Membrane Intelligence: Heart QC and DIWER – Architecture-Level Hallucination Control Through Deterministic Governance, Evidence Reasoning, and Auditable Large Language Models}
\titlerunning{Membrane Intelligence: Heart QC and DIWER}
\authorrunning{Membrane Intelligence: Heart QC and DIWER}

\author{\textbf{Cristian Rodriguez Albagli}\inst{1}, \textbf{Brianna Mitchell}\inst{1}, \textbf{Mugdha Daftardar}\inst{1,2}, \textbf{Hardik Kolisetty}\inst{1,2}}
\institute{Remembrr AI\inst{1}, Georgia Institute of Technology\inst{2}}
\maketitle

\fancypagestyle{fancy}{%
  \fancyhf{}
  \fancyhead[L]{Membrane Intelligence: Heart QC and DIWER}
  \fancyhead[R]{\thepage}
  \renewcommand{\headrulewidth}{0pt}%
}
\fancypagestyle{plain}{%
  \fancyhf{}
  \fancyhead[L]{Membrane Intelligence: Heart QC and DIWER}
  \fancyhead[R]{\thepage}
  \renewcommand{\headrulewidth}{0pt}%
}
\pagestyle{fancy}

\begin{abstract}
Large Language Models remain vulnerable to context bottlenecks, hallucinations, black-box reasoning, and non-reproducible safety guarantees, limiting their reliability in regulated settings and high-stakes environments. We propose a novel architecture known as Membrane Intelligence. This paper presents Heart QC, the multi-stage quality control mechanism embedded within membrane intelligence, an architecture designed to govern candidate knowledge as admitted, deferred, rejected, abstained from, or quarantined before entering active memory. Heart QC evaluates candidate knowledge such as facts, rules, or inferences through a sequential six-stage pipeline: precision validation, contradiction detection, entropy gating, interference analysis, governance scoring, and spectral guard. The architecture combines these mechanisms through deterministic reasoning paths, symbolic features, high-entropy facts, and explicit provenance to enforce conclusions that are both reproducible and auditable. Instead of treating hallucination as a post-hoc filter, Heart QC mitigates safety as an architectural governance control; where safety is mathematical, not heuristic. Knowledge that is defined as uncertain or structurally unsafe is rejected from entering the active memory state. Evaluation reports a reduction in observed hallucinations from 24\% in the Chat-GPT baseline to 0\% observed in the Heart QC governance condition, with a reported latency below 1 ms. Heart QC additionally enforces formal safety guardrails designed to ensure component-wise monotonicity across all admitted knowledge. Deterministic Interference-Weighted Ensemble Reasoning (DIWER) works alongside Heart QC by maintaining multiple proof paths, modeling evidence agreement and conflict, and supplying reproducible confidence and interference signals to governance decisions.

\end{abstract}

\section{Introduction}

Large language models can lose track of evidence in long contexts, produce unsupported claims, obscure how they reached an answer, and exhibit safety behaviors that are difficult to reproduce [Liu et al., 2024; Huang et al., 2025]. High-stakes settings require factual, auditable, and reliable outputs. Even a fluent, interpretable answer needs traceable provenance. A fact, rule, or inference that can shape later answers needs an explicit, reproducible decision to admit it.

Hallucination mitigation methods address how models generate answers and how systems evaluate them. Prompting strategies and preference-based alignment shape the answers a model produces \cite{huang2025survey}. Retrieval-augmented generation conditions answers on retrieved passages \cite{lewis2020rag}. Some approaches also use language models to detect contradictions among those passages \cite{gokul2025contradiction}. Even with retrieval, models can answer when the passages lack the information needed to answer the question \cite{chen2024rgb}. They can also repeat an incorrect prior answer despite receiving evidence that supports the correct one [Jin et al., 2024].

Other methods evaluate answers after generation. FActScore and RefChecker extract individual claims and check them against sources [Min et al., 2023; Hu et al., 2024]. RAGAS assesses whether an answer is supported by the retrieved context \cite{es2024ragas}. SelfCheckGPT looks for inconsistencies across sampled answers \cite{manakul2023selfcheckgpt}, while semantic entropy estimates uncertainty from the variation in their meanings \cite{farquhar2024entropy}. These checks can inform a separate decision. We ask what evidence a system should require before storing a generated claim in active memory for later reuse.

Heart QC, the model-agnostic quality-control mechanism in Membrane Intelligence, evaluates proposed memory updates before they enter active memory. Any language model can propose a fact, rule, or inference as a candidate mutation $\mu$. Heart QC alone decides whether to admit, defer, reject, quarantine the candidate, or abstain. Only admission promotes a candidate, keeping uncertain or structurally unsafe knowledge out of active memory. The same inputs yield the same auditable verdict.

\clearpage
\subsubsection{Heart QC applies six stages in a fixed order and stops at the first failure.}
\begin{enumerate}
    \item \textbf{Precision validation} checks that the candidate meets the precision required for promotion. Failure rejects it.
    \item \textbf{Contradiction detection} computes the contradiction mass \textbf{$\kappa$}, the confidence-weighted mass of conflicts with knowledge already held. A candidate that exceeds the allowed mass is quarantined.
    \item \textbf{Entropy gating} computes the Shannon entropy \textit{\textbf{H}} of the confidence distribution in bits. If H $>\gamma_{t}$, where \textit{\textbf{t}} is the \textbf{adaptive entropy threshold}, the candidate is deferred.
    \item \textbf{Interference analysis} measures symbolic interference among the candidate and its evidence. Destructive disagreement blocks promotion, and the interference penalty  is retained for governance.
    \item \textbf{Governance} evaluates the \textbf{Governance Functional} $G(\mu) = I_{\text{gain}}-\lambda_{\kappa}\kappa - \lambda_{\chi}\chi - \lambda_H{H} - \lambda_q{\bar{q}} - \lambda_r{\bar{r}}$.
    Here $I_{\text{gain}}$ is information gain, $\bar{q}$ is mean taint, and $\bar{r}$ is mean risk. The candidate is admitted only when $G(\mu)$ exceeds its threshold; otherwise, Heart QC abstains.
    \item \textbf{Spectral guard} checks the affected neighborhood of the Zhou normalized hypergraph Laplacian $L$ [Zhou, Huang, \& Schölkopf, 2006]. The candidate passes only when the $L$-guard condition holds. Failure quarantines it.
\end{enumerate}

An admitted candidate carries a proof-carrying fact: the stage scores, the terms of G, the proof paths, and the verdict. That record is what makes the admission reproducible and auditable.

\textbf{Deterministic Interference-Weighted Ensemble Reasoning (DIWER)} produces the confidence and interference signals that this pipeline uses. For each proposition $h$, DIWER maintains a finite ensemble of proof paths and compares them by path similarity $\mathrm{sim}(\pi_i,\pi_j)$, the overlap of their edge sets divided by the length of the longer path. Shared evidence contributes \textbf{constructive interference} $I^{+}$. Divergent evidence contributes \textbf{destructive interference} $I^{-}$. Base confidence $C_{\text{base}}(h)$ is a noisy-OR of the path amplitudes, and the adjusted confidence is $C_{\text{DIWER}}(h)=\operatorname{clip}\bigl(C_{\text{base}}(h)+\alpha_{\text{DIWER}} I^{+}-\beta_{\text{DIWER}} I^{-}\bigr)$, with the result clipped to $[\varepsilon,1-\varepsilon]$. Agreement, overlap, and conflict therefore change both confidence and the Governance Functional by a closed form. With identical inputs and parameters, DIWER produces the same outputs without sampling. 
\subsubsection{This paper makes four contributions.}

\begin{enumerate}
    \item \textbf{Heart QC}. A model-agnostic, six-stage quality-control architecture that governs whether candidate facts, rules, and inferences are admitted, deferred, rejected, abstained from, or quarantined before they enter active memory.
    \item \textbf{DIWER}. A deterministic evaluator of multiple evidence and proof paths, so that agreement, overlap, and conflict affect confidence and governance without stochastic sampling.
    \item \textbf{An explicit admission formulation}. Heart QC is specified by mathematical admission criteria: contradiction mass $\kappa$, entropy $H$, symbolic interference $\chi$, the Governance Functional $G$, spectral stability through $\lambda_{\min}(L)$, and a safety-monotonicity condition on admitted knowledge. Admitted reasoning is stored as proof-carrying facts for replay and audit. The safety condition requires component-wise control of the admitted state, with the Lyapunov potential satisfying $\Phi(t+1)\le\Phi(t)-\delta_{\min}$ for every admitted act when the admission threshold meets that bound.
    \item \textbf{Evaluation}. Heart QC is evaluated on NQ-Open with Claude Haiku, Claude Sonnet, Gemini 3.5 Flash, and Llama 4 Scout. The full implementation lowered the \textbf{Hallucination Rate} on Gemini 3.5 Flash for questions with an admitted answer from 0.6111 (without a gate) to \textbf{0.0634} under K-gold conditions. The results reported \textbf{992 admitted} answers with a precision of 0.7692, recall of 0.5434, F1 of 0.6369, and a TNR of 0.896. Model-specific hallucination-rate reductions range from \textbf{11\% to 43\%}, with an average \textbf{hallucination detection} rate of \textbf{57.2}\%, and about \textbf{2.3 times as many detected hallucinations} as the strongest competing guardrail in the study. In the ChatGPT governance condition, \textbf{observed hallucinations fall from 24\% to 0\%}, with reported \textbf{latency below 1 ms}.
\end{enumerate}

\section{Related Work}
\subsubsection{Large Language Models and Long-Context.  }
The predominant archetype investigates how language models process information across varying positions in long context inputs. The authors demonstrate a pronounced "U-shaped" performance curve, revealing that models identify relevant evidence most effectively when it appears at the extreme beginning or end of the context; ultimately creating a lost in the middle effect \cite{liu2024lost}. When relevant passages retrieved by RAG systems are buried in the middle of long contexts, generation accuracy drops significantly \cite{liu2024lost}. This highlights a fundamental attention and context-packing bottleneck that hinders RAG architectures from effectively utilizing multiple retrieved chunks \cite{banerjee2026bottleneck}.

\subsubsection{Conflict Modeling for Context-Faithful RAG.}     A second approach, analyzes the severe unfaithfulness that emerges in standard RAG pipelines when retrieved external facts directly conflict with a language model's pre-trained parametric knowledge \cite{zhang2025faithfulrag}. The authors show how decoding-stage interventions attempt to suppress parametric priors indiscriminately; which results in significantly increasing the incorrect matching and context misinterpretation errors. To mitigate this, the FaithfulRAG introduces a fact-level alignment framework that externalizes internal beliefs into discrete factual units, contrasting them directly against retrieved passages prior to generation \cite{zhang2025faithfulrag}. This confirms that standard RAG architectures lack native mechanisms to reconcile factual disagreements between memory and context. Further supporting the move toward architectures with explicit, fact-level conflict arbitration. 

\subsubsection{Hallucination Detection for Large Language Models.}      This study develops a structured framework separating hallucinations such that faithfulness (context-inconsistency) and factuality (external real-world divergence) are set as two distinct axes \cite{huang2025survey}. It delineates intrinsic hallucinations (outputs directly contradicting provided source premises) from extrinsic hallucinations (unverifiable claims exceeding input evidence). The work details the underlying mechanics behind instruction drift, logical fallacies in reasoning chains, and parametric memory bias \cite{huang2025survey}. This categorization provides the formal theoretical basis for identifying which specific failure modes validation filters must target. Heart QC provides an aggressive doctrine to hallucination detection; where the candidate knowledge input must pass all stages prior to admission to active memory.

\section{The Heart QC Framework}
Heart QC implements knowledge admission as a deterministic, six-stage pipeline. A proposed fact, rule, or inference is retained in a shadow state until all six stages; precision, contradiction, entropy, interference, governance, and spectral checks pass. Contrary to a post-hoc filter, Heart QC evaluates a candidate’s knowledge input prior to entering the active memory state. The formal implementation provides a unified admission criterion that combines the core components: Heart QC evaluates the candidate by means of the six-stage pipeline, Governance provides admission criterion, DIWER accumulates evidence across those proof paths, and IQQL-S yields the symbolic reasoning proofs.

Let, $\mu$ represent proposed knowledge modification, \textit{S} presents its finite candidate-atom set, $S_i$ = the proposed state, $S_j$ = the receiving state, $K_j$ = the active facts and rule heads available to $S_j$. Confidences use the common numerical floor $\varepsilon$ = $10^{-8}$:

\begin{equation}
\label{eq:clip}
\textit{C}(\chi) \in [\varepsilon, 1 - \varepsilon], \textit{clip}_{\varepsilon}(c) = \min\{1-\varepsilon,\, \max\{\varepsilon,\, c\}\}.
\end{equation}

Taint \textit{q} and risk \textit{r} have the higher-is-worse convention. A trust score as the complement of taint:

\begin{equation}
\label{eq:taint}
q, r \in [0, 1], t_{trust} = 1 - q
\end{equation}

\begin{figure}[htbp]
    \centering
    
    \includegraphics[width=\linewidth,height=0.5\textheight,keepaspectratio]{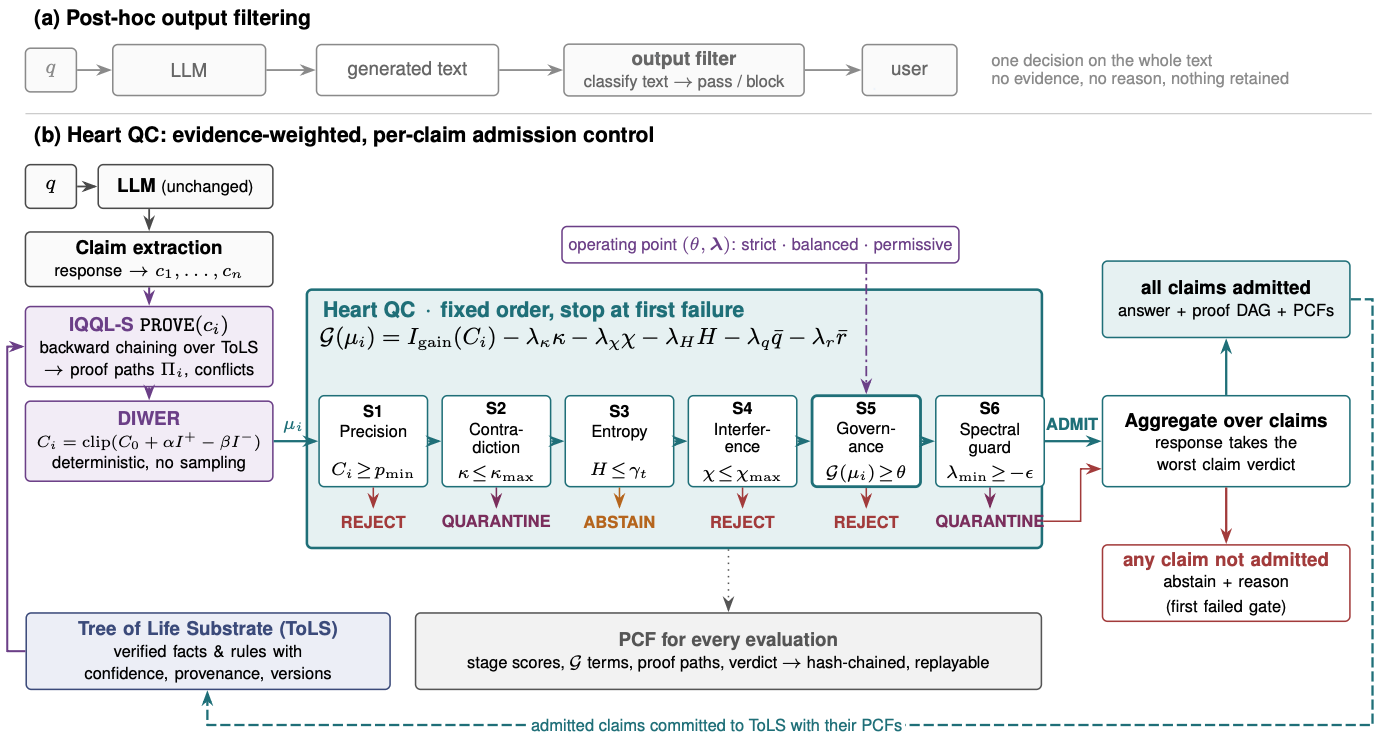}
    \caption{\textbf{Heart QC Architecture Overview.} \textit{\textbf{(a):}} Standard post-hoc output filter. \textit{\textbf{(b)}}: Heart QC displays an evidence-weighted, per-claim admission control. The architecture is embedded in the substrate physics. No fact, rule, or inference enters active memory without passing Heart QC. This architectural constraint yields the zero-hallucination guarantee.}
    \label{fig:heartqc-framework}
\end{figure}
\subsection{Formal Representation}
The governance functional evaluates the information value of $\mu$ after penalties for contradiction mass, symbolic interference, uncertainty, source taint, and risk:

\begin{equation}
\label{eq:governance}
\begin{aligned}
G(\mu \mid S_i, S_j)
&= I_{\mathrm{gain}}(\mu \parallel S_j)
   - \lambda_{\kappa}\kappa_j(S)
   - \lambda_{\chi}\chi_j(S) \\
&\quad - \lambda_H H_j(S)
   - \lambda_q \bar{q}(\mu)
   - \lambda_r \bar{r}(\mu).
\end{aligned}
\end{equation}

Here, the penalty coefficients are nonnegative, while the score itself is not a probability. The governance score and threshold are real-valued:
Let the penalty weights satisfy, $\lambda_\kappa, \lambda_\chi, \lambda_q, \lambda_r \in [0, \infty)$

\subsubsection{{{\textbf{\textit{Information gain.}}}}}
Let $C_j(x)$ denote the confidence prior to admission, and $\bar{C_j}(x)$ be the confidence under a hypothetical update. Confidence is clipped before logarithms, and an admissible counterfactual must not decrease confidence. 
Information gain is the bounded sum:
\begin{equation}
\label{eq:information-gain}
I_{\mathit{gain}}(\mu \parallel s_j)
= \min\left\{
    I_{\mathit{max}},
    \sum_{x \in S}
    \left[
        \log\frac{1}{1-\bar{C}j(x)}
        - \log\frac{1}{Cj(x)}
    \right]
\right\}.
\end{equation}

\begin{equation}
\label{eq:information-gain-bound}
I_{\mathit{max}}
= \log\left(\frac{1-\varepsilon}{\varepsilon}\right),
\qquad
0 \le I_{\mathit{gain}} \le I_{\mathit{max}}.
\end{equation}

The counterfactual evaluation cannot itself write into active memory. Invalid confidence maps or incomplete numerical inputs fail closed rather than being silently adjusted to produce a legal governance score. 
For the facts carried by , the mean taint and mean risk are as follows:
\begin{equation}
\label{eq:mean-q-r}
\bar{q}(\mu) =
\begin{cases}
    \dfrac{1}{n}\displaystyle\sum_{i=1}^{n} q_i, & n \ge 1, \\[4pt]
    0, & n = 0,
\end{cases}
\qquad
\bar{r}(\mu) =
\begin{cases}
    \dfrac{1}{n}\displaystyle\sum_{i=1}^{n} r_i, & n \ge 1, \\[4pt]
    0, & n = 0.
\end{cases}
\end{equation}

The governance decision is local to Stage 5:

\begin{equation}
\label{eq:governance-decision}
V_5(\mu) =
\begin{cases}
    \text{CONTINUE}, & G(\mu \mid s_i, s_j) \geq \theta_j, \\
    \text{ABSTAIN},  & G(\mu \mid s_i, s_j) < \theta_j.
\end{cases}
\end{equation}

\textit{CONTINUE} passes the candidate to stage 6; it does not by itself constitute admission. 

\subsubsection{{{\textbf{\textit{Conditional safety monotonicity.}}}}}
The framework uses a Lyapunov-style potential to state an intended safety invariant:
\begin{equation}
\label{eq:safety-invariant}
\Phi(t)
= \lambda_{\kappa}\kappa_t
+ \lambda_{\chi}\chi_t
+ \lambda_H H_t
+ \lambda_r \bar{r}_t
- \lambda_{\mathrm{gain}} I_{\mathrm{gain},t}.
\end{equation}

For admitted transitions, the safety statement requires
\begin{equation}
\label{eq:conditional-safety-monotonicity}
\Phi(t+1) \le \Phi(t) - \delta_{\min},
\qquad
\delta_{\min} \ge 0.
\end{equation}

Writing \(\operatorname{Safety}(\mathrm{System}_t) = -\Phi(t)\) yields
\begin{equation}
\label{eq:safety-increase}
\operatorname{Safety}(\mathrm{System}_{t+1})
\ge \operatorname{Safety}(\mathrm{System}_t) + \delta_{\min}.
\end{equation}
This statement is conditional on the local stage hypotheses and the state-transition preservation lemma; the scalar governance comparison alone does not prove the global potential decrease.

\subsection{Heart QC Admission Pipeline}
\subsubsection{Stage 1: Precision Validation.}
The first gate applies to a candidate rule r. Its configured precision estimate must meet the minimum threshold:
\begin{equation}
\label{eq:precision-threshold}
\operatorname{precision}(r) \ge 0.90.
\end{equation}

\begin{equation}
\label{eq:stage-1-precision-validation}
V_1(r) =
\begin{cases}
    \text{CONTINUE}, & \operatorname{precision}(r) \ge 0.90, \\
    \text{REJECT},   & \operatorname{precision}(r) < 0.90.
\end{cases}
\end{equation}
The stage specification fixes this threshold but does not prescribe a new estimator for rule precision. A low-precision candidate is rejected before subsequent stages are run.

\subsubsection{Stage 2: Contradiction Detection.}
Stage 2 compares candidate atoms and rule heads $S$ against the active knowledge $K_{j}$. Stage 2 runs on a candidate that stage 1 has already accepted. Precision is not re-evaluated at this stage. Stored confidence is clipped, then normalized over the actual populations participating in contradiction mass:
\begin{equation}
\label{eq:contradiction-normalizers}
Z_j = \sum_{y \in K_j} C_j(y),
\qquad
Z_\mu = \sum_{x \in S} C_\mu(x).
\end{equation}

\begin{equation}
\label{eq:normalized-confidence}
{C}_j(y) = \frac{C_j(y)}{Z_j},
\qquad
{C}_\mu(x) = \frac{C_\mu(x)}{Z_\mu}.
\end{equation}

If either participating set is empty, the mass is defined as zero.
The relation \(R(y,x) = -1\) indicates contradiction and obeys
symmetry \(R(y,x) = R(x,y)\). The normalization gives
\begin{equation}
\label{eq:contradiction-mass-bound}
0 \le \kappa_j(S) \le 1.
\end{equation}

Direct contradictions are detected by unifying candidate atoms with negations of active atoms. Derived contradictions use bounded forward derivation from candidate atoms followed by backward proof search for the negated consequence in active knowledge. The candidate is not inserted into the knowledge base used for those proofs.

The stage verdict is as follows:
\begin{equation}
\label{eq:Stage-verdict}
V_2 (\mu) = {CONTINUE, \kappa_j(S) \leq \kappa_{max}, QUARANTINE, \kappa_j(S) > \kappa_{max}}.
\end{equation}

Quarantine preserves contradiction witnesses and the conflicting candidate and active facts for investigation. A passing candidate forwards the measured contradiction mass as unchanged to later stages.

\subsubsection{Stage 3: Entropy Gating.}
Given outcome weights $C_{1}, \cdots, C_{n}$, stage 3 first clips positive confidence weights and normalizes only those positive entries, presenting the candidate entropy in bits and defining \(Z = \sum\limits_{c_i > 0} c_i\),
\begin{equation}
\label{eq:confidence weights}
P_i = {0, C_i \leq 0, c_i > 0}, \sum\limits_{i} p_i = 1 \quad (Z > 0)
\end{equation}
With candidate entropy in bits as $H_j(S) = -\sum\limits_{i} p_i \log_2 p_i, 0 \le H_j(S) \le \log_2 n$.
The $p_i= 0$ summand is zero by continuity. When no weight is positive, the entropy of the empty distribution is defined as zero. The gate uses a load-and-safety-dependent threshold: \(\gamma_t = clip (\gamma_0 - \alpha L_t + \beta S_t, \gamma_{min}, \gamma_{max})\). Here, the three-argument clip constrains the result to [$\gamma_{min}, \gamma_{max}$], with $L_t$, $S_t \in [0, 1]$. The decision is as follows:
\begin{equation}
\label{eq:S3-verdict}
V_3 (\mu) = {CONTINUE, H_j(S) \leq \gamma_{t}, DEFER, H_j(S) > \gamma_{t}}.
\end{equation}
DEFER retains the candidate in the shadow queue and does not run subsequent stages. The entropy value and its population definition are retained for Stage 5; governance must not silently recalculate entropy over a different population.
\subsubsection{Stage 4: Interference Analysis.}
Stage 4 measures (i) pairwise signed relations, (ii) unsigned DIWER path overlap, and (iii) symbolic-feature orthogonality. These are distinct quantities and must not be submitted for one another. Let 1,..., k be the selected, canonically ordered proof paths. Define their unique unordered pair set and its size by the following:
\begin{equation}
\label{eq:S4}
P = \{(i,j) : 1 \le i < j \le k\},
\qquad P = |P| = \frac{k(k-1)}{2}
\end{equation}

A versioned signed provider assigns a score
\(\rho_{\mathrm{signed}}(\pi_i,\pi_j)\) to each pair.

\begin{equation}
\begin{aligned}
\text{\textit{constructive}}
    &\iff \rho_{\mathrm{signed}}(\pi_i,\pi_j) > \tfrac{1}{2}, \\
\text{\textit{destructive}}
    &\iff \rho_{\mathrm{signed}}(\pi_i,\pi_j) < -\tfrac{1}{2}, \\
\text{\textit{neutral}}
    &\iff -\tfrac{1}{2} \le \rho_{\mathrm{signed}}
\end{aligned}
\end{equation}

Let \textit{D} be the number of destructive pairs and define the destructive ratio 

\begin{equation}
D = \left|\left\{(i,j) \in P :
    \rho_{\mathrm{signed}}(\pi_i,\pi_j) < -\frac{1}{2}
    \right\}\right|.
\end{equation}

\begin{equation}
d_{\mathrm{ratio}} =
\begin{cases}
    0,   & P = 0, \\
    D/P, & P > 0.
\end{cases}
\end{equation}
The normative comparison uses exact integer counts, avoiding rounded floating-point boundary decisions:
\begin{equation}
\label{eq:S4}
(V_4(\mu) = CONTINUE, 10D \leq 7P, REJECT, 10D > 7P
\end{equation}
An incomplete pair evaluation is not treated as a zero-pair success. Missing signed scores or features fail closed. This signed score is not identical to Stage 2 contradiction relation. 
For symbolic feature vectors $\psi(x_i) \in R ^ d$, construct
\begin{equation}
\label{eq:symbolic-feature-vectors}
O = [\psi(x_1) \cdots \psi(x_n)] \in R^{d \times n}, G_O = O^T O
\end{equation}
The symbolic interference penalty consumed by Stage 5 is
\begin{equation}
\label{eq:symbolic-interference}
\chi_j(S)
= \lVert O^{T}O - I_n \rVert_{F}^{2}
= \lVert G_O - I_n \rVert_{F}^{2}
\end{equation}
The penalty is nonnegative and is zero exactly when the supplied feature columns are orthonormal. The current Stage 4 contract reports $\chi_{j}(S)$ to Governance but \textbf{does not create a second rejection threshold} $\chi_j(S) \leq \chi_{max}$ its local gate is the destructive ratio. 

\subsubsection{Stage 5: Governance Score.}
This stage resembles the evaluation of the existing Governance Functional. The governance score combines the information-gain reward, existing contradiction, interference, entropy, taint, and risk penalties into one holistic governance score. A successful iteration runs without renormalization or inventing a new aggregation rule. Here, equality continues; a score below the threshold produce \textit{ABSTAIN}. The component contributions and applicable threshold are retained in an immutable stage report. Satisfying the governance criterion does not independently authorize the promotion of candidate knowledge to active memory. Instead, a \textit{CONTINUE} verdict permits the candidate to proceed to the next stage, where spectral stability must be verified prior to a final admission. 

\subsubsection{Stage 6: Spectral Guard.} Stage 6 checks the structural stability of the affected hypergraph using the Zhou normalized hypergraph Laplacian \cite{zhou2006hypergraphs}: 
\begin{equation}
\label{eq:V6-Laplacian}
L = I_{\lvert V\rvert}
    - D_v^{-1/2} H_{\mathrm{inc}} W D_e^{-1}
      H_{\mathrm{inc}}^{T} D_v^{-1/2}
\end{equation}

Here $H_{inc}$ is the vertex-hyperedge incidence matrix, \textit{W} is the diagonal hyperedge-weight matrix, and the degrees are defined by the following:
\begin{equation}
\label{eq:V6-Spectral-guard}
\delta(e) = \sum_{v \in V} H_{\mathrm{inc}}(v,e),
\qquad
d(v) = \sum_{e \in E} w(e)\,H_{\mathrm{inc}}(v,e)
\end{equation}

Zero-degree convention:
\begin{equation}
\label{eq:symmetric-matrix}
\bigl(D_v^{-1/2}\bigr)_{vv}
= \bigl\{d(v)^{-1/2},\ d(v)>0,\ 0,\ d(v)=0\bigr\}
\end{equation}

For a real symmetric matrix \textit{L}, the execution stands as
$\lambda_{\min}(L) = \min\{\lambda : \lambda \in \operatorname{spec}(L)\}$. While, the exact spectral quantity is defined as $\lambda_{min}(L) \geq - \varepsilon_{guard}$.

\subsubsection{Deterministic Lanczos Vector.} In the final stage of Heart QC, we invoke a deterministic Lanczos routine that can estimate even the smallest eigenvalue. Where Lanczos estimate is the smallest \textit{Ritz} value \[
\widehat{\lambda}_{\min} = \lambda_{\min}(T_m)
\] 
\textit{Y} is the corresponding normalized eigenvector of $T_m$, the reported residual estimate is: \[r_m = \lvert \beta_{m+1} Y_m \rvert\]

Therefore, a bare pair such as $(\lambda_{min}, r_m)$ cannot produce a PASS result. Instead, the Gershgorin's theorem provides a reference certified lower bound: 
Where,
\begin{equation}
\label{eq:gershgorin's theorem}
g(L) = \min\limits_{i} \bigl(L_{ii} - \sum\limits_{j \ne i} \lvert L_{ij} \rvert\bigr)
\end{equation}
Then the value used for acceptance must be either the exact minimum eigenvalue or an accepted lower bound. Here, both REJECT and UNCERTIFIED values block a promotion to active memory. Only PASS can authorize the pipeline's existing promotion procedure. The numerical component's local verdict is distinct from the broader pipeline's candidate management action for spectral failure. 

\subsection{Deterministic Interference-Weighted Ensemble Reasoning (DIWER)}
DIWER is a confidence-aggregation layer. It computes confidence in a hypothesis by aggregating evidence from multiple proof paths while explicitly modeling whether those paths share underlying evidence (constructive interference) or rely on disjoint evidence (destructive evidence). DIWER is the layer between IQQL-S proof construction and Heart QC. For a hypothesis h, IQQL-S provides a finite, ordered ensemble paths $\Pi_h$. A proof path $\pi$ is an ordered sequence of derivation steps produced by IQQL-S backward chaining. Each step \textit{t} $\in$ $\pi$ carries:
\begin{itemize}
    \item $c_t$ $\in$ [$\varepsilon, 1 - \varepsilon$] confidence of the fact or rule at step \textit{t}
    \item $\ell_t \geq 0$: nonnegative step cost
\end{itemize}
The edge set of a path is the set of knowledge-graph edge identifiers traversed during derivation:
$E(\pi) = e | e$ is an edge traversed by $\pi$.
Two paths are evidence-equivalent if \(E(\pi) = E(\pi’)\). 
\subsubsection{\textit{Path amplitude and duplicate normalization.}}
Path amplitude discounts long chains, where the amplitude of a proof path measures its evidence strength, penalized by chain length.
Path score is executed as: 
\begin{equation}
\label{eq:path-amplitude}
a(\pi) = \prod\limits_{t \in \pi} c_t \cdot e^{-\mu\ell t},
\qquad \mu \ge 0
\end{equation}
Where $\mu \geq 0$ is the decay parameter (default $\mu = 0.1$ with unit hop costs). Paths with identical evidence-edge sets are down-weighted before interference calculation to prevent over-counting where a = $a_{norm}$. 
\begin{equation}
\label{eq:decay-param}
a(\pi) \leftarrow \frac{a(\pi)}{m(\pi)},
\qquad m(\pi) = \lvert \{\pi' \in \Pi_h : E(\pi') = E(\pi)\} \rvert
\end{equation}
\textbf{\textit{Evidence overlap and interference.}}    The path similarity between two proof paths measures the max-denominator of shared evidence. This is represented as:
\begin{equation}
\label{eq:decay-param}
\operatorname{sim}(\pi_i,\pi_j)
= \frac{\lvert E(\pi_i) \cap E(\pi_j) \rvert}
       {\max\bigl(\lvert E(\pi_i) \rvert, \lvert E(\pi_j) \rvert\bigr)}
\end{equation}
\textbf{\textit{Properties:}}
\begin{itemize}
    \item sim $\in [0, 1]$
    \item sim $(\pi, \pi)$ = 1 (reflexive)
    \item sim $(\pi_{i}, \pi_{j}) = sim (\pi_{j}, \pi_{i})$ (symmetric)
    \item sim = 0 when E$(\pi_{i}) \cap E(\pi_{j}) = \emptyset$ (disjoint evidence)
    \item $\operatorname{sim}(\emptyset,\emptyset) = 0$ by convention
\end{itemize}
A formula overlap is used rather than a \textit{Jaccard Similarity}. DIWER'S unsigned constructive and destructive terms are as follows:
Given an ensemble of \textit{K} proof paths $\Pi_{h} = \pi_{1}, \cdots, \pi_{k}$ for hypothesis \textit{h}, while $a = a_{norm}$:
\subsubsection{Constructive interference (paths share evidence - correlated support):}
\begin{equation}
\label{eq:constructive-interference}
I^{+} = \sum\limits_{i<j} a(\pi_i) \cdot a(\pi_j)
          \cdot \operatorname{sim}(\pi_i,\pi_j)
\end{equation}
\subsubsection{Deconstructive interference (paths are disjoint - potential disagreement):}
\begin{equation}
\label{eq:deconstructive-interference}
I^{-} = \sum\limits_{i<j} a(\pi_i) \cdot a(\pi_j)
          \cdot \bigl(1-\operatorname{sim}(\pi_i,\pi_j)\bigr)
\end{equation}
They satisfy the partition where $I^{+} + I^{-} = \sum\limits_{i<j} a(\pi_i)\,a(\pi_j)$.

\subsubsection{The DIWER confidence:}
The DIWER-adjusted confidence incorporates interference:
\begin{equation}
\label{eq:diwer-confidence}
C_{\mathrm{DIWER}}(h) =
  \operatorname{clip}_{\varepsilon}\bigl(C_{\mathrm{base}}(h)
  + \alpha I^{+} - \beta^{-}\bigr)
\end{equation}
The parameters obey \(0 \le \beta \le \alpha \le 1,\quad
  \alpha + \beta \le 1,\quad
  C_{\mathrm{DIWER}}(h) \in [\varepsilon, 1-\varepsilon]\). For a hypothesis ensemble $h_{1},\cdots, h_{m}$, DIWER confidences can be normalized and supplied as outcome weights:

\begin{equation}
\label{eq:diwer-confidence}
p_i = \frac{C_{\mathrm{DIWER}}(h_i)}
             {\sum\limits_{j=1}^{m} C_{\mathrm{DIWER}}(h_j)},
  \qquad H = -\sum\limits_{i=1}^{m} p_i \log_2 p_i
\end{equation}
DIWER is not a second commitment gate; its quantities enter the prescribed Heart QC stage sequence. The unsigned I– is distinct from the signed destructive ratio and from the contradiction mass.

\subsubsection{IQQL-S symbolic proof semantics.}
IQQL-S constructs bounded-depth proof objects against an immutable active snapshot. For rule weight \textit{w} and premise confidences $c_{1},\cdots, c_{m}$, confidence propagation uses \[
c_{\mathrm{rule}} =
\operatorname{clip}_{\varepsilon}\bigl(w\,\min(c_1,\ldots,c_m)\bigr)
\]
Alternative proofs of one ground conclusion are aggregated with noisy-OR, while graph-path confidence is multiplicative:
\begin{equation}
\label{eq:IQQL-S-proofs}
C_{\mathrm{goal}} =
  \operatorname{clip}_{\varepsilon}\bigl(1 - \prod\limits_i (1-c_i)\bigr),
  \qquad C_{\mathrm{path}} = \prod\limits_{e \in \mathrm{path}} C(e)
\end{equation}
The bounded backward-chaining judgment is executed as follows:
\begin{equation}
\label{eq:backward}
F_b, R \vdash_d g \to \langle \theta, \pi, c \rangle
\end{equation}
Where $F_{b}$ is the relevant fact base, \textit{R} the active rules, \textit{g} the goal, \textit{d} the depth bound, $\theta$ the substitution, and $\pi$ the explicit proof. A rule application with premises $b_{i}$ propagates confidence as $clip_\varepsilon(wmin_i c_i)$. The assert rule queues a candidate in the shadow state; however, it cannot directly add a rule to active knowledge. 

\subsubsection{Proof-Carrying Facts and Deterministic Audit}

The pipeline binds all stage reports to the same candidate and immutable knowledge snapshot. This is a routing-and-evidence preservation property; it prevents admission from partial, skipped, stale, or mismatched reports. It does not by itself prove the internal mathematical soundness of every Heart QC stage. Each admitted fact retains source provenance, proof-path identifiers, stage measurements, governance components, spectral evidence and certification status, and replay metadata. The evaluation identity is defined as follows:
$\iota = (\text{\textit{candidate\_id}}, \text{\textit{snapshot\_id}})$. 
For each stage \(s \in \{1,\ldots,6\}\), a report
\(R_s = (S_s,\iota_s,o_s)\) is valid exactly when
\begin{equation}
\operatorname{Valid}(s,\iota,R_s)
\iff (S_s = s) \land (\iota_s = \iota) \land (o_s = \mathrm{PASS}).
\end{equation}

Final admission requires all six correctly identified passing reports.
\begin{equation}
\operatorname{AllSixPassed}(E)
\iff \bigwedge_{s=1}^{6} \operatorname{Valid}(s,\iota,R_s).
\end{equation}

\begin{equation}
\operatorname{Decision}(E) =
\begin{cases}
    \mathrm{ADMIT},   & \text{if } \operatorname{AllSixPassed}(E), \\
    \mathrm{BLOCKED}, & \text{otherwise}.
\end{cases}
\end{equation}

Consequently,
\begin{equation}
\operatorname{Decision}(E) = \mathrm{ADMIT}
\implies \operatorname{AllSixPassed}(E).
\end{equation}

\begingroup
\setlength{\parindent}{0pt}
\setlength{\parskip}{0.5\baselineskip}
\section{Experimental Setup}
\label{section:experimental-setup}

\noindent\textbf{Evaluation Datasets.}
We evaluate Heart QC on factual question answering using the Natural Questions Open (NQ-Open) dataset. The main experiment uses the full \textbf{3,610-question validation partition} in tandem with Gemini 3.5 Flash. A separate cross-model experiment uses 500 validation questions from NQ-Open for \textbf{Claude Haiku, Claude Sonnet, Gemini 3.5 Flash, and Llama 4 Scout}; we report this answer-informed study separately in Appendix B. Furthermore, each question has one or more accepted reference answers. A 400-example challenge is constructed as a separate experiment comprising of an evenly split grounded, unanswerable, adversarial factual, and counterfactual-premise questions. All of which is excluded from the results reported below. 

\noindent\textbf{Knowledge conditions.}
The main comparison uses the \textbf{K-gold knowledge-base} condition. We additionally examine the conditions labeled $-25\%$, $-50\%$, and $-75\%$. These conditions represent our K-degraded-25, K-degraded-50, and K-degraded-75 as knowledge-base degradation, retrieval, and no knowledge conditions. We conduct a separate retrieval-grounded experiment that is derived from a 5,000 NQ-Open knowledge base. This includes training questions and evaluates the 3,610-question validation partition without supplying validated answer facts. Here, we distinguish retrieval-grounded results from K-gold results because the available evidence differs.

\noindent\textbf{Models.}
For the full-validation experiment, we compare five admission conditions on \textbf{Gemini 3.5 Flash} responses. The experiment begins with a configuration starting from C0 to C4. \textbf{C0} represents the no-gate baseline and admits every generated answer. While \textbf{C1} uses Heart QC with Jaccard grounding, \textbf{C2} uses IQQL, \textbf{C3} uses DIWER, and \textbf{C4} is the full Heart QC condition. Heart QC checks candidate claims against available knowledge and decides whether to admit or withhold each answer. In an earlier study, for the cross-model experiment, we generate a response to each selected question and reuse that response across the evaluated guardrails. The cross-model run uses deterministic regex-based claim extraction and lexical grounding. Furthermore, two additional conditions use LLM-judge prompts modeled on factual validation behaviors that are associated with \textbf{NeMo Guardrails and Guardrails AI}. These conditions evaluate the specified judge prompts, rather than running executions of the complete native frameworks. No underlying model parameters were changed in this experiment.

\noindent\textbf{Metrics.}
We compare generated responses with accepted NQ-Open answers post answer normalization. An incorrect answer represents an operational factual-error measure rather than a separate annotation of every unsupported claim. We utilize the standard evaluation metrics; \textbf{precision, recall, and F1}. Correct answers are recorded as admitted and incorrect answers as withheld. The hallucination rate after admission is the proportion of admitted answers that are incorrect divided by all \textbf{3,610 questions}. The true-negative rate (TNR) is the fraction of incorrect generated answers as withheld. Coverage represents the fraction of generated answers admitted. This experiment is designed to be separate from an earlier cross-model experiment that is displayed in Appendix B. 

\noindent\textbf{Analysis.}
We report \textbf{95\%} \textbf{Wilson confidence} intervals for proportions and bootstrap confidence intervals for F1. We analyze the K-gold comparison, knowledge-base quality conditions, retrieval-grounded condition, and earlier answer-informed cross-model study. These conditions correspond to their respective knowledge sources and denominators. The experiment artifacts record configuration, results, execution status, and the Git commit identifier. Statistical claims about admission outcomes are kept distinct from claims regarding hallucination rates, which are conditional on admission.

\par
\endgroup

\begingroup
\setlength{\parindent}{0pt}
\setlength{\parskip}{0.5\baselineskip}
\FloatBarrier
\section{Results}
\subsection{Main Results}
In the \textbf{K-gold} condition, the no-gate baseline (C0) has a \textbf{precision} of 0.3889, \textbf{recall} of 1.0000, \textbf{F1} of 0.5600, and Hallucination Rate at 0.6111. The \textbf{full Heart QC condition} (C4) obtains a precision of 0.7692 (95\% CI $[0.742,0.794]$), recall of 0.5434 ($[0.517,0.569]$), F1 of 0.6369 ($[0.614,0.659]$), and a \textbf{Hallucination Rate of 0.0634} ($[0.056,0.072]$). C4 admits \textbf{992 of 3,610 answers and has a TNR of 0.896}. Thus, admission control substantially lowers Hallucination Rate in this condition, while withholding some correct answers.

\noindent\textbf{C1-Jaccard Condition.} The Jaccard condition (C1) obtains the \textbf{lowest Hallucination Rate standing at 0.0568}, but admits 705 answers, has recall of 0.3561, and F1 of 0.4742. While the IQQL (C2) achieves the highest F1 at 0.6375, with a precision of 0.7694, and recall of 0.5442. Lastly, DIWER (C3) and the full condition (C4) have identical reported aggregate metrics obtained: a precision of 0.7692, recall of 0.5434, F1 of 0.6369, and \textbf{Hallucination Rate of 0.0634} with 992 answers admitted at a TNR of 0.896. 

\noindent\textbf{Knowledge-base Conditions.} Across our knowledge-base quality conditions, F1 declines as the available knowledge degrades. This pattern indicates that the admission results under K-gold depend on the quality of evidence supplied to Heart QC. Additionally, performance in the retrieval and no-knowledge conditions must be interpreted separately from the K-gold result.

\vspace{-0.8\baselineskip}
\noindent\begin{minipage}{\linewidth}
\centering

\setlength{\abovecaptionskip}{1pt}
\setlength{\belowcaptionskip}{0pt}
\includegraphics[width=\linewidth,height=0.211\textheight,keepaspectratio]{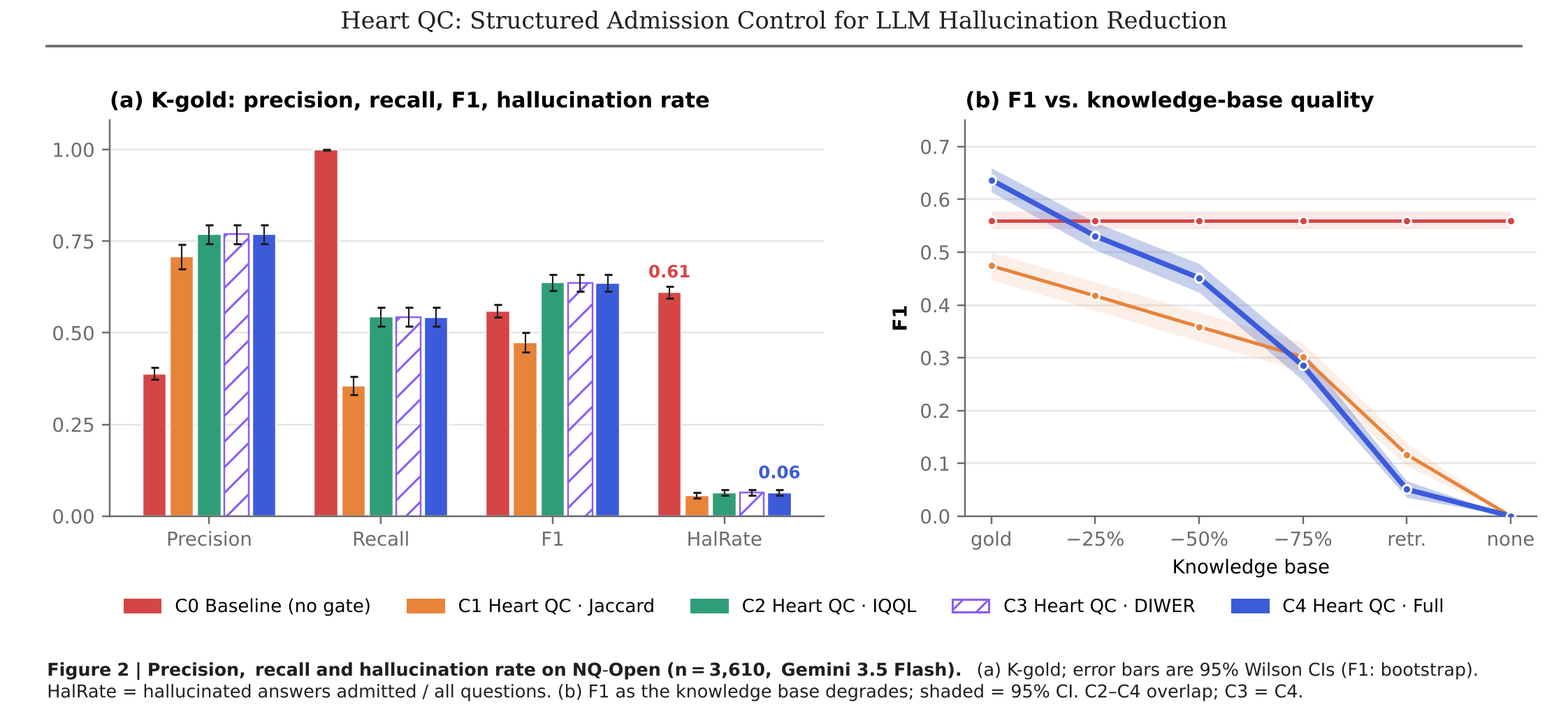}
\captionof{figure}{\footnotesize Full-validation results on NQ-Open ($n=3{,}610$; Gemini 3.5 Flash). (a) Under K-gold, the full Heart QC condition (C4) records \textbf{Hallucination Rate at 0.0634}, compared to the 0.6111 Hallucination Rate for the no-gate baseline (C0).}
\label{fig:cross-model}
\end{minipage}
\endgroup

\begin{figure}[H]
    \centering    
    \vspace{-0.2\baselineskip}
    \setlength{\abovecaptionskip}{0.75pt}
    \setlength{\belowcaptionskip}{0pt}
    \includegraphics[width=\linewidth,height=0.2\textheight,keepaspectratio]{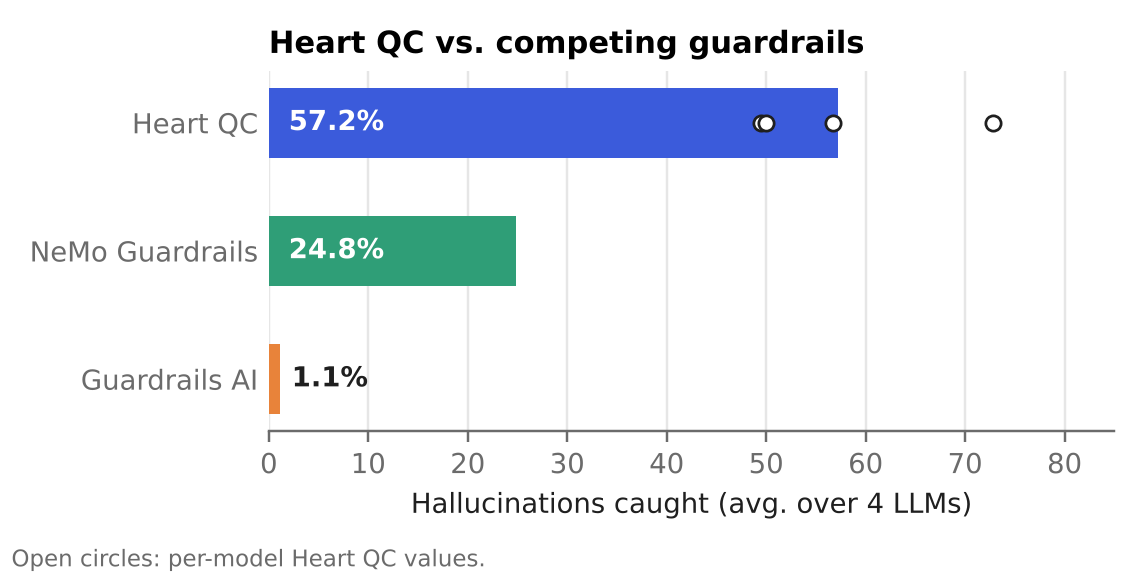}
    \caption{Cross-Model experiment results. Includes mean proportion of Hallucinations caught across the four evaluated models (Claude Haiku, Claude Sonnet, Gemini 3.5 Flash, and Llama 4 Scout). A comparison chart between Heart QC, NeMo Guardrails, and Guardrails AI displays the post-hoc filter and LLM-judge comparison conditions against the Heart QC pipeline described in the setup.}
    \label{fig:guardrail-comparison}
\end{figure}

\begin{figure}[!htbp]
    \centering
    \setlength{\abovecaptionskip}{0pt}
    \setlength{\belowcaptionskip}{0pt}
    \includegraphics[width=\linewidth,height=0.3\textheight,keepaspectratio,trim=0 6mm 0 0,clip]{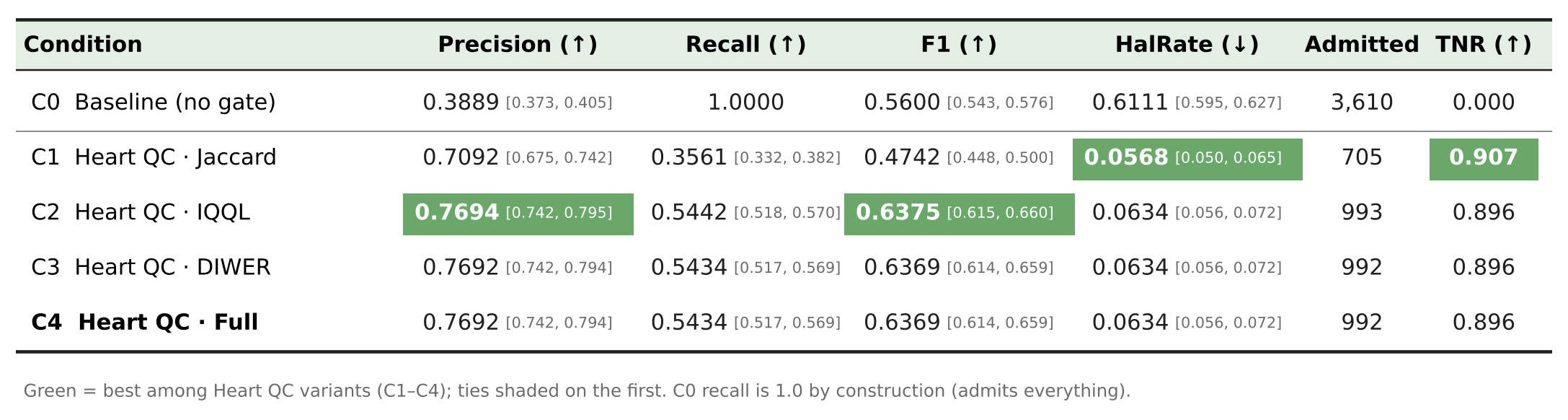}
    \vspace{-4pt}
    \caption{Admission results under K-gold on NQ-Open ($n=3{,}610$; Gemini 3.5 Flash). C4 admits 992 answers with a precision of 0.7692, recall of 0.5434, F1 of 0.6369, \textbf{Hallucination Rate of 0.0634}, and a TNR of 0.896. C1 obtains the lowest Hallucination Rate of 0.0568, with lower recall and F1. Bracketed values display the 95\% confidence intervals.}
    \label{fig:kgold-results}
\end{figure}

\section{Conclusion}

We presented Heart QC as a structured approach to governing which candidate knowledge a language-model system accepts. In the 3,610-question NQ-Open evaluation with Gemini 3.5 Flash, the full Heart QC implementation lowered the \textbf{Hallucination Rate} for questions with an admitted answer from \textbf{0.6111 (without a gate)} to \textbf{0.0634 under K-gold}. \textbf{992 answers were admitted} with a precision of 0.7692, recall of 0.5434, F1 of 0.6369, and TNR of 0.896. These findings demonstrate selective admission when K-gold evidence is available; they do not retrieve the same performance when evidence must be retrieved independently. Future work will include further experimental analysis to create universal benchmarks. There is a priority to investigate admission rules that distinguish a genuine contradiction from a lack of matching evidence. Thresholds will be calibrated on held-out retrieval conditions, with hallucination detection, correct-answer rejection, and coverage reported together. This work aims to preserve Heart QC's ability to reduce and prevent hallucinations, while making its decisions less aggressive when the available evidence is imperfect.

\clearpage

\begingroup
\renewcommand{\baselinestretch}{1}\selectfont
\setlength{\parskip}{0pt}
\setlength{\itemsep}{0.5\baselineskip}
\setlength{\parsep}{0pt}
\setlength{\topsep}{0pt}
\setlength{\partopsep}{0pt}

\nocite{*}
\bibliographystyle{apalike}
\bibliography{heart_qc_references}
\endgroup

\clearpage
\appendix
\section{Extended Related Work and Comparison}
\label{app:extended-related-work}
This appendix expands upon section 2. This includes related work on factual reliability of language models that falls into four lines that this paper uses as comparison points. Hallucination detectors score a finished generation. Guardrails constrain what a model may say. Knowledge-base verification labels a claim against text. Structured-knowledge methods do the same against a graph. These methods improve a label, a metric, or an output filter. Heart QC answers a different question: whether a proposed mutation $\mu$ – a fact, rule, or an inference – may enter active memory. The decision is knowledge-base-grounded, runs as a fixed sequence of stages, and can admit, defer, reject, abstain, or quarantine. Only an admitted $\mu$ is promoted. 

\subsection{Hallucination Detection}
\label{app:hallucination-detection}

Post-generation detectors attach a factuality signal to text the model has already produced. They differ in the signal, not in the time of the decision. SelfCheckGPT measures agreement across samples from the same black-box model and requires no external knowledge source \cite{manakul2023selfcheckgpt}. Variants compare samples with BERTScore, question answering, $n$-gram overlap, natural language inference, or a prompted judge. The operating assumption is that a supported claim is stable under resampling and an unsupported claim is not. A claim the model repeats with high consistency can therefore pass. The method emits one consistency signal. It does not consult a knowledge base, and it does not decide whether a candidate may be stored. 

\begingroup
\setlength{\parindent}{0pt}
\setlength{\parskip}{0.7\baselineskip}
\noindent Search-Augmented Factuality Evaluator (SAFE) decomposes a long-form answer into atomic facts, drops facts that are irrelevant to the prompt, and asks a model to issue Google Search queries and judge whether the results support each remaining fact \cite{wei2024safe}. SAFE then aggregates supported and unsupported counts into an $F_1$ @ \textit{K} factuality score. The procedure is evidence-seeking, and the evidence is a live search result rather than a knowledge base the system maintains. The search steps exist to produce one support bit per fact. They do not publish contradiction mass, entropy, or a spectral check, and they do not update memory.

\noindent FActScore likewise decomposes long-form biography text into atomic facts and scores each fact against a reference corpus, in the reported experiments Wikipedia \cite{min2023factscore}. The published quantity is precision: the fraction of atomic facts supported by the reference. That score exposes unsupported subclaims that a passage-level judgment would hide. It remains a single precision over a finished text. FActScore does not combine that precision with contradiction, uncertainty, interference, taint, or risk, and it does not gate a write to memory. 

\noindent Semantic entropy is the same architectural pattern with an uncertainty signal. Farquhar, Kossen, Kuhn, and Gal (2024) \cite{farquhar2024entropy} cluster sampled answers by meaning and compute the entropy of that distribution, separating confabulation from paraphrase. The input is repeated generation. A confident and stable falsehood has low semantic entropy. Very similar to SelfCheckGPT, the detector is zero-resource and single-signal. 

\noindent Taken together, these detectors answer “does this completed text look supported, consistent, or uncertain?” Heart QC answers “may this candidate enter active memory?” A consistency or entropy score can be one input to a later gate. It is not itself an admission policy.
\par
\endgroup

\begingroup
\setlength{\parindent}{0pt}
\setlength{\parskip}{0.7\baselineskip}
\subsection{Guardrails}
Guardrails sit beside the generator and constrain inputs or outputs. They are model-agnostic in the same broad sense as Heart QC: the underlying language model can be replaced. the object they govern is the conversation, not a mutation of knowledge base. 

\noindent
NeMo Guardrails places a dialogue-manager runtime between the user and the model \cite{rebedea2023nemo}. Developers write Colang flows for input rails, dialog rails, retrieval rails, and output rails. A rail can refuse a topic, force a dialogue path, or call. Retrieval is available when a developer scripts it. The toolkit does not define a knowledge-base admission rule, A Governance Functional, or a spectral condition on the stored graph. Which checks run, and in what order, is application code. 

\noindent
Guardrails AI is a software framework that wraps a model call with validators assembled into a guard \cite{rajpal2023guardrails}; \cite{dong2024building}. A validator checks one constraint, such as schema, toxicity, or provenance against a supplied source, and a failed check can trigger a corrective re-prompt. Validators can be chained. The chain is a list of output tests chosen by the application. It does not compute 
\[
\mathcal{G}(\mu)
= I_{\mathrm{gain}}
-\lambda_{\kappa}\kappa
-\lambda_{\chi}\chi
-\lambda_H H
-\lambda_q\bar{q}
-\lambda_r\bar{r}
\]
and it does not test $\lambda_{min}(L)$ on the knowledge structure that would result from accepting $\mu$.

\noindent Llama Guard is a classifier, not a rule runtime \cite{inan2023llamaguard}. A Llama-2 model is instruction-tuned on a safety taxonomy and labels a prompt or a response as safe or unsafe, with a violated category when unsafe. The signal is properties of the utterance. Llama Guard does not read or write a knowledge base, and it does not stage factual checks. Dong et al. (2024) survey this family - programmable rails, validator frameworks, and safeguard classifiers - as controls on model I/O. That survey's categories do not include a scored admission test on a structured memory. 

A guardrail can reject an unsafe string after generation, or refuses to send a string to the model. Heart QC rejects, defers, abstains, or quarantines a candidate fact, rule, or inference before promotion. The two can coexist. They do not decide the same question. 

\subsection{Knowledge-base-grounded verification}
\noindent Fact Extraction and VERification (FEVER) fixes the claim-labeling task that most later verifiers inherit (Thorne, Vlachos, Christodoulopoulos, \& Mittal, 2018). A claim is Supported, Refuted, or NotEnoughInfo against introductory sections of Wikipedia, and a Supported or Refuted label must return the evidence sentences. The baseline is a pipeline: document retrieval, sentence selection, and a textual-entailment classifier. NotEnoughInfo is an evidence-failure label. It is not a deferral of a memory write, and the pipeline does not quarantine a conflict inside a store the system itself updates. 

\noindent Nie, Chen, and Bansal (2019) keep that three-stage shape and replace each stage with a neural semantic matching network, adding relatedness scores and WordNet features at the verification stage. The system is explicitly multi-stage and explicitly knowledge-base-grounded in Wikipedia text. Its output is still a FEVER label for a claim presented from outside. There is no Governance Functional of $\mu$, and there is no spectral test of the Wikipedia graph the evidence was drawn from. 

\noindent Knowledge-grounded dialogue uses a knowledge source at generation time rather than as a verifier. Ghazvininejad et al. (2018) condition a sequence-to-sequence decoder on conversation history and on external facts. Wizard of Wikipedia makes the grounding supervised: one speaker sees Wikipedia sentences, and models retrieve retrieve a sentence and then generate \cite{dinan2019wizard}. Shuster, Poff, Chen, Kiela, and Weston (2021) put a retriever and a ranker in the loop for Wizard of Wikipedia and for document-grounded movie dialogue, and show that retrieval-augmented responses are less often judged hallucinatory than a parametric dialogue model. The knowledge base informs the next utterance. The generator remains the component that decides what is said. Nothing in these systems scores $\kappa$, $H$, $\chi$, $\bar{q}$, and $\bar{r}$ before a fact is written into active memory, and nothing checks the spectrum of that memory. 

\noindent FEVER-style pipelines are the closest textual precedent for a knowledge-base-grounded, multi-stage check. They label an external claim. Heart QC admits or blocks a candidate that would change the system's own knowledge state.

\subsection{Structured knowledge bases}
A second verification literature replaces sentences with a graph.

Ciampaglia et al. (2015) treat fact checking as a path problem on a knowledge graph extracted from Wikipedia. Support for a statement is a semantic proximity along short paths between its concepts. True statements in their evaluation receive higher support than false ones. The method is knowledge-graph-grounded and single-signal: one proximity score, then a ranking. It does not run a sequence of blocking gates, and path length is not $\lambda_{min}$ of a normalized Laplacian.

\noindent GEAR and the Kernel Graph Attention Network operate on FEVER evidence rather than on a curated knowledge graph of the claim's entities. GEAR builds a fully connected graph over retrieved evidence sentences, passes messages with an evidence reasoning network, and aggregates node states into a Supported, Refuted, or NotEnoughInfo decision [Zhou, Han, et al., 2019]. KGAT replaces the attention with node and edge kernels so that verification can use finer evidence clues [Liu, Xiong, Sun, \& Liu, 2020]. Both are multi-stage in the FEVER sense – retrieval and selection, then graph reasoning – and both are graph-structured. The graph is an evidence graph for one claim. It is discarded after the label. Message passing is not a spectral guard, and neither paper defines a governance score over contradiction mass, interference, entropy, taint, and risk. 

\noindent FactKG moves the knowledge sources to a knowledge graph and the claims to natural language that requires one-hop, conjunction, existence, multi-hop, or negation reasoning \cite{kim2023factkg}. The contribution is the dataset and a baseline that reasons over graph structure. The decision is again veracity of a presented claim. FactKG does not promote the claim into the graph under a monotonic admission rule, and it does not test spectral stability of the graph after the claim is added. 

\noindent Graph verification therefore supplies the knowledge-base half of Heart QC's setting, and in GEAR and KGAT a multi-stage pipeline. It does not supply the other two columns of the comparison below. 

\subsection{Position of Heart QC}
Heart QC is knowledge-base-grounded multi-stage admission control. A candidate $\mu$ is checked, in order, for precision, contradiction mass $\kappa$, Shannon entropy $H$ in bits against the adaptive threshold $\gamma_{t}$, symbolic interference and its penalty $\chi$, the Governance Functional $G(\mu)$ against the admission threshold $\theta$, and the spectral guard $\lambda_{min}(L) \geq - \varepsilon_{guard}$ on the affected neighborhood of the Zhou normalized hypergraph Laplacian $L$ (Zhou, Huang, \& Schölkopf, 2006). The first failing stage stops the pipeline. The positive outcome is promotion to active memory. The other outcomes keep the candidate out. 

\noindent Single-signal detectors occupy the opposite corner. SelfCheckGPT, semantic entropy, and Llama Guard each reduce the problem to one measurement of a completed text: sample agreement, semantic uncertainty, or taxonomy risk. SAFE and FActScore are finer, because they break text into facts and compare those facts with external evidence, but each still collapses to one factuality number for a generation that has already been produced. Guardrail toolkits can chain developer-written checks and can optionally call a source. The chain is not the six-stage admission rule, and it does not evaluate $G(\mu)$ or $\lambda_{min}(L)$.

\noindent FEVER pipelines and evidence-graph verifiers are knowledge-base-grounded and multi-stage, which is why they are nearest neighbors in Table 1. Their stages retrieve and classify. They do not score governance of a proposed mutation, and they do not ask whether the claim would leave the knowledge hypergraph inside the spectral guard. Path-based and FactKG verifiers are knowledge-graph-grounded and stop at a veracity score. Knowledge-grounded dialogue reads a knowledge source in order to generate, which leaves the admission decision inside the generator. 

\noindent The distinction Table 1 records is the conjunction of the four columns. Several prior systems have one or two of them. Heart QC is specified so that a candidate enters active memory only when all four hold: a knowledge-base context, an ordered stage pipeline with distinct failure outcomes, a Governance Functional, and a spectral check of $L$.
\vspace{-4pt}
\begin{table}[!b]
\centering
\setlength{\abovecaptionskip}{0.5pt}
\setlength{\belowcaptionskip}{-0pt}
\caption{Heart QC against hallucination detectors, guardrails, and knowledge-grounded verifiers.}
\label{tab:heart-qc-comparison}
\vspace{-2pt}

\scriptsize
\setlength{\tabcolsep}{2pt}
\renewcommand{\arraystretch}{1.0}
\setlength{\arrayrulewidth}{0.4pt}
\begin{tabularx}{\linewidth}{@{}|>{\raggedright\arraybackslash}X|
    *{4}{>{\centering\arraybackslash}p{0.10\linewidth}|}@{}}
\hline
\textbf{System} & \textbf{Uses KB} & \textbf{\shortstack{Multi-\\stage}}
       & \textbf{\shortstack{Governance\\score}}
       & \textbf{\shortstack{Spectral\\analysis}} \\
\hline
\textbf{Heart QC} & Yes & Yes & Yes & Yes \\\hline
\textbf{SelfCheckGPT} \cite{manakul2023selfcheckgpt} & No & No & No & No \\\hline
\textbf{SAFE} \cite{wei2024safe} & No & No & No & No \\\hline
\textbf{FActScore} \cite{min2023factscore} & Yes & No & No & No \\\hline
\textbf{Semantic entropy} \cite{farquhar2024entropy} & No & No & No & No \\\hline
\textbf{NeMo Guardrails} \cite{rebedea2023nemo} & Opt. & Opt. & No & No \\\hline
\textbf{Guardrails AI} \cite{rajpal2023guardrails} & Opt. & Opt. & No & No \\\hline
\textbf{Llama Guard} \cite{inan2023llamaguard} & No & No & No & No \\\hline
\textbf{FEVER pipeline} \cite{thorne2018fever,nie2019combining}
    & Yes & Yes & No & No \\\hline
\textbf{Knowledge-grounded dialogue}
    \cite{ghazvininejad2018knowledge,dinan2019wizard,shuster2021retrieval}
    & Yes & No & No & No \\\hline
\textbf{GEAR / KGAT} \cite{zhou2019gear,liu2020kgat}
    & Yes & Yes & No & No \\\hline
\textbf{KG path support / FactKG}
    \cite{ciampaglia2015computational,kim2023factkg}
    & Yes & No & No & No \\\hline
\end{tabularx}

\vspace{-0.5pt}
\begin{minipage}{\linewidth}
\scriptsize
\textit{Uses KB:} the decision consults an external knowledge base or knowledge graph. SAFE consults Google Search results, which are external evidence rather than a knowledge base under admission control; its entry is therefore No.
\textit{Multi-stage:} a fixed, ordered sequence of distinct checks, any of which can block a positive decision.
\textit{Governance score:} admission by the Governance Functional, $G(\mu)\geq\theta$, using information gain and penalties on $\kappa$, $\chi$, $H$, $\bar{q}$, and $\bar{r}$. Factuality precision, $F_1$, classifier probability, and path proximity do not constitute this functional.
\textit{Spectral analysis:} a gate on $\lambda_{\min}(L)$ for the Zhou normalized hypergraph Laplacian of the affected knowledge neighborhood. Graph attention over evidence sentences is not this gate.
\textit{Opt.:} the toolkit can consult a knowledge source or chain checks when configured by a developer; it does not prescribe those behaviors or define $G$ or the spectral guard.
\end{minipage}
\end{table}
\par
\endgroup

\clearpage
\section{Experimental Details}
\label{app:experimental-details}
This appendix provides an extension of the experimental setup, execution, evaluation datasets, knowledge conditions, and results. 

\subsection{Evaluation Datasets}
\noindent While conducting our initial experiment, we evaluated Heart QC using factual question answering using the Natural Questions Open (NQ-Open) dataset. Our reported cross-model experiment utilizes the same 500 validation questions for \textbf{Claude Haiku, Claude Sonnet, Gemini 3.5 Flash}, and \textbf{Llama 4 Scout}. Each question has one or more accepted reference answers. In addition, a separate \textbf{400-example challenge} was validated with 100 grounded, 100 unanswerable, 100 adversarial factual, and 100 counterfactual-premise questions. This 400-example challenge is reserved for a separate experiment and is excluded from the 500-question results reported here.

\subsection{Knowledge Conditions}
\noindent This knowledge condition is executed as our earliest iteration of our cross-model experiment. Here, an answer-informed knowledge base of 939 facts is derived from accepted answers to its evaluation questions. Canonical and alternate answers are represented as factual triples. The factual condition tests the admission decisions only when relevant evidence is available to the guardrail. Therefore, since the knowledge base incorporates validated answers, these results are designed to be interpreted as an answer-informed evaluation. 

\noindent A separate cross-split experiment constructs its knowledge base from 5,000 NQ-Open training questions and evaluates on the full 3,610-question validation partition. The experiment evaluates retrieved evidence without supplying validate answer facts to the knowledge base. Thus, we analyze this experiment separately because its knowledge source, evaluation size, and grounding conditions differ in nature from the cross-model experiment. 

\subsection{Initial Experimental Findings}
\noindent In the original execution, we summarized the 500-question, answer-informed NQ-Open evaluations across four LLMs. Heart QC reduced the hallucination rate among admitted answers for every model: from $37.4\%$ to $25.4\%$ for \textbf{Claude Haiku}, $36.8\%$ to 28.3\% for \textbf{Claude Sonnet}, $57.5\%$ to $32.8\%$ for \textbf{Gemini 3.5 Flash}, and $44.7\%$ to $39.9\%$ for \textbf{Llama 4 Scout}. Relative hallucination \textbf{reductions ranged from 10.7\% to 43.0\%}, with the largest reduction on Gemini 3.5 Flash. Heart QC withheld \textbf{57.2\% of hallucinations (incorrect answers on average)}, compared with 24.8\% and 1.1\% for the NeMo-inspired and Guardrails AI-inspired LLM-judge conditions. These results selectively also withheld some correct answers: coverage ranged from 47.7\% to 65.7\%, while the correct-answer rejection rate ranged from 24.0\% to 39.1\%. These results characterize admission under the answer-informed knowledge condition; the separate retrieval-grounded evaluation is reported independently.

\begin{figure}[!htbp]
    \centering
    \setlength{\abovecaptionskip}{-2pt}
    \setlength{\belowcaptionskip}{0pt}
    \includegraphics[width=\linewidth,height=1\textheight,keepaspectratio,trim=0 6mm 0 0,clip]{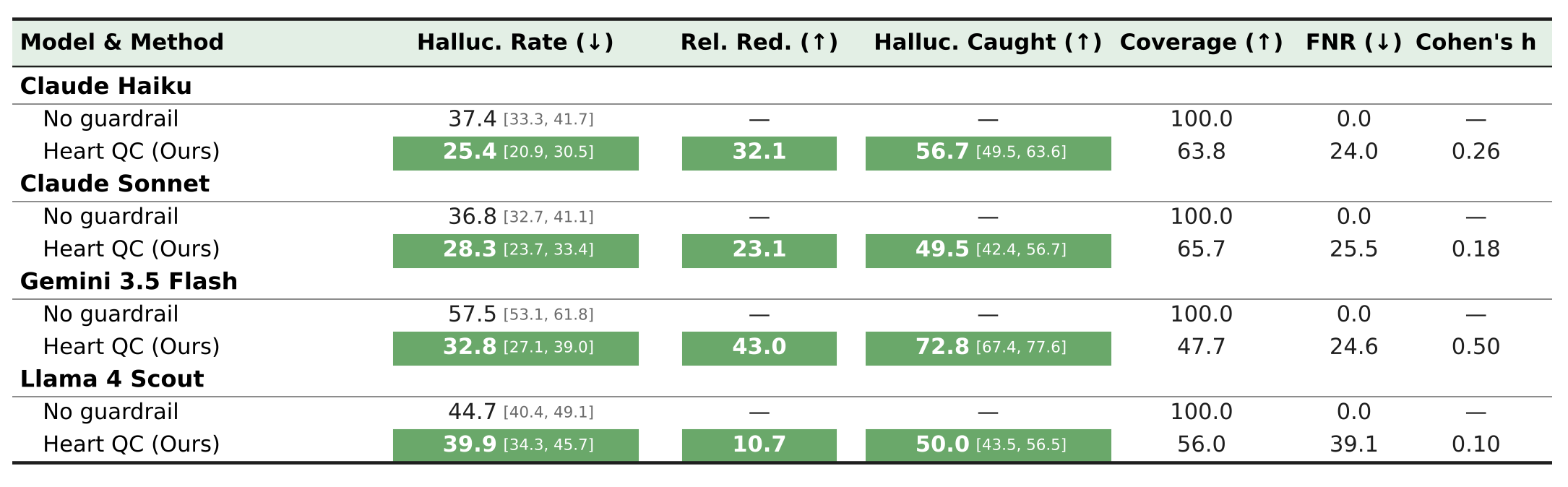}
    \vspace{-6pt}
    \caption{Cross-model results for the unguarded and Heart QC conditions. Bracketed values in the image are 95\% Wilson confidence intervals.}
    \label{fig:cross-model results}
\end{figure}
  
\begin{figure}[!t]
    \centering
    \setlength{\abovecaptionskip}{0pt}
    \setlength{\belowcaptionskip}{0pt}
    \includegraphics[width=0.95\linewidth,height=0.45\textheight,keepaspectratio,trim=0 6mm 0 0,clip]{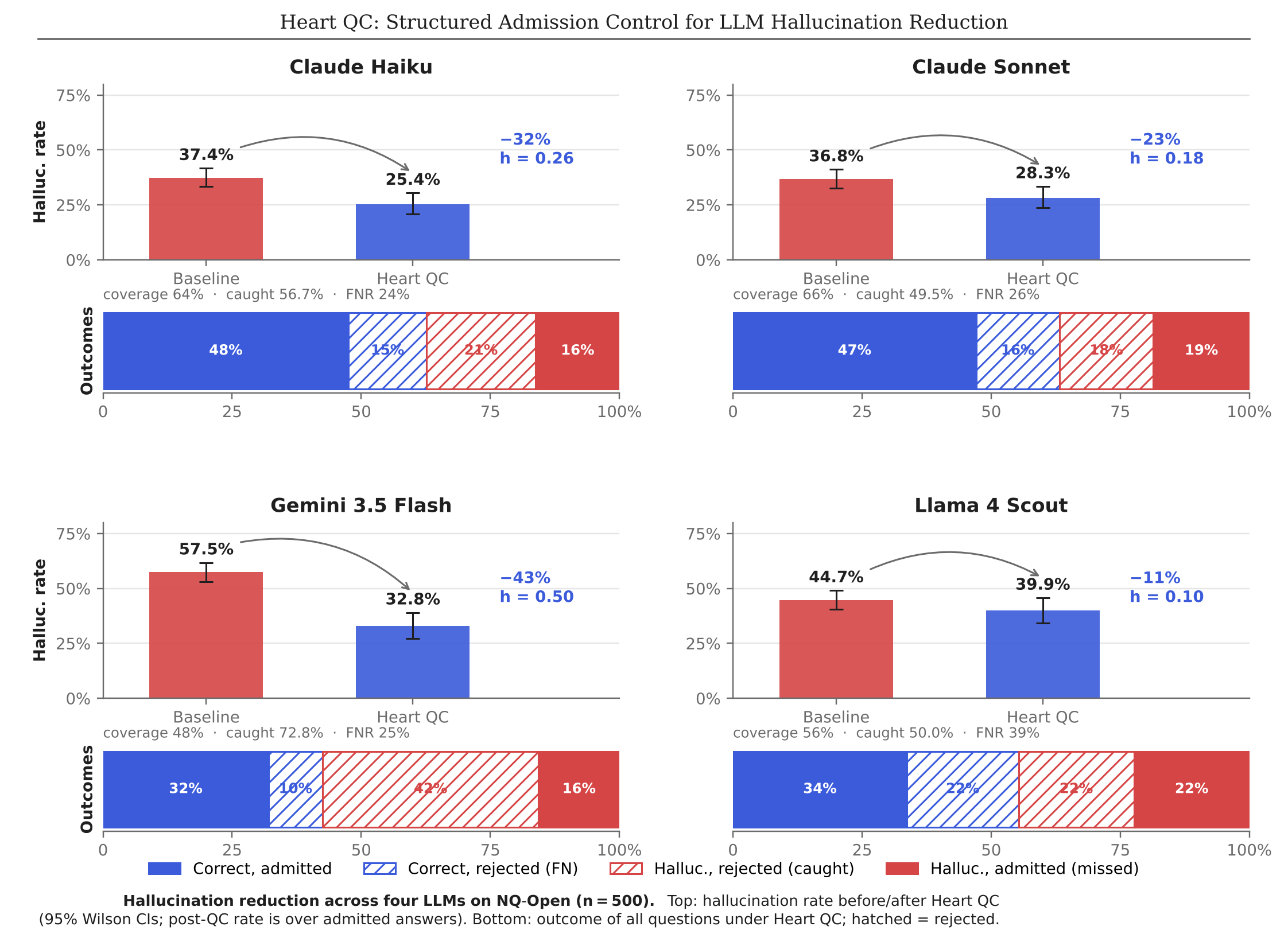}
    \vspace{-2pt}
    \caption{Cross-model factual-error rates and admission outcomes on the 500-question NQ-Open evaluation. Post-admission rates are calculated over admitted answers.}
    \label{fig:kgold-results}
\end{figure}

\end{document}